%% file: ac_latex.tex
\documentclass[11pt]{article}
\usepackage[preprint]{acl}
\usepackage{times}
\usepackage{latexsym}
\usepackage[T1]{fontenc}
\usepackage[utf8]{inputenc}
\usepackage{microtype}
\usepackage{inconsolata}
\usepackage{graphicx}
\usepackage{tikz}
\usetikzlibrary{positioning,arrows.meta,fit,backgrounds,calc,shapes.geometric}
\usepackage{amsmath,amssymb}
\usepackage{booktabs}
\usepackage{multirow}
\usepackage{longtable}
\usepackage{xcolor}
\usepackage{enumitem}
\usepackage{float}
\usepackage[capitalize]{cleveref}
\usepackage{listings}
\usepackage[normalem]{ulem}
\usepackage{xspace}
\newif\ifdraftmode
\draftmodetrue
  \ifdraftmode
    \newcommand{\todo}[1]{{\color{red}\textbf{[TODO: #1]}}}
    \newcommand{\placeholder}[1]{{\color{blue}[PLACEHOLDER: #1]}}
    \newcommand{\suggest}[1]{{\color{teal}\textbf{[suggestion: #1]}}}
    \newcommand{\revact}[2]{{\color{orange}\textbf{[#1: #2]}}}
  \else
    \newcommand{\todo}[1]{}
    \newcommand{\placeholder}[1]{}
    \newcommand{\suggest}[1]{}
    \newcommand{\revact}[2]{}
\fi
\newcommand{\bcubed}{B\textsuperscript{3}}
\newcommand{\bcp}{B\textsuperscript{3}P}
\newcommand{\bcr}{B\textsuperscript{3}R}
\newcommand{\bcf}{B\textsuperscript{3}F1}
\newcommand{\sys}[1]{\texttt{#1}}

\newcommand{\methodName}{AutoRankCS\xspace}
\newcommand{\weightedSampling}{disagreement-weighted\xspace}

\title{\methodName: Automatic Ranking of Clustering~Systems through~LLM~Judges}

\author{
  Monica Leone$^{1}$ \quad
  Alberto Gasparin$^{2}$ \\
  \textbf{Sebastian Steindl$^{3}$ \quad
  Laura Aina$^{3}$ \quad
  Nikos Voskarides$^{3}$} \\[0.5ex]
  Amazon \\
  $^{1}$Paris, France \quad
  $^{2}$Berlin, Germany \quad
  $^{3}$Barcelona, Spain \\[0.5ex]
  \texttt{monnileo@amazon.fr} \quad
  \texttt{albgas@amazon.de} \\
  \texttt{\{sebstei,eailaura,nvvoskar\}@amazon.es}
}

\begin{document}
\maketitle

\begin{abstract}
Evaluating text clustering typically requires gold labels, which are expensive to obtain at scale.
We present \methodName, a reference-free framework that decomposes clustering quality as two prompt-based judgement tasks: precision (are a cluster's items mutually coherent?) and recall (were equivalent items wrongly split apart?).
Together, these reveal whether a system over-merges unrelated items or over-splits coherent ones, with item-level judgements that illustrate each failure.
Given competing clustering systems over the same corpus, \methodName samples a small subset of items, obtains binary LLM judgements on each axis, and ranks systems by the fraction of items judged error-free. 
This reference-free ranking reproduces the gold \bcubed{} metric ordering at Kendall $\tau{=}0.76$ for precision and $\tau{=}0.57$ for recall across six dataset families (where $\tau{=}0$ indicates no association and $\tau{=}1$ perfect agreement).
Importantly, judging roughly 5-10\% of a corpus already suffices to preserve the full system ranking.
Our results hold across two backbone LLMs tested as judges.

\end{abstract}

\section{Introduction}
\label{sec:intro}

Text clustering partitions a corpus into groups of semantically related items.
It underpins intent discovery, topic modeling, deduplication, and
large-scale corpus organization. 
Yet, evaluating clustering quality remains challenging. Standard external metrics, like  normalized mutual information (NMI)~\cite{strehl2002nmi},
Adjusted Rand Index (ARI)~\cite{hubert1985ari}, V-measure~\cite{rosenberg2007vmeasure}, and \bcubed{}~\cite{bagga1998bcubed} require gold labels, which are expensive to obtain, often unavailable at scale, and inherently bound to the corpus they were collected on.
Moreover, most of these metrics reduce a partition to a single number: a system that over-merges unrelated topics and one that over-splits a coherent group can achieve identical NMI, while requiring opposite interventions.
We propose \textbf{\methodName}, a reference-free framework that recasts clustering quality as two prompt-based LLM judgements, tied to precision and recall, respectively: are a cluster's items mutually coherent, and were related items wrongly split apart?
%

\input{figures/pipeline}
In deployed settings, evaluation is often comparative: given a production system
and one or more alternatives, practitioners need to determine which performs
better~\cite{vanstaden2024abcde,hoyle2025proxann}.
Thus, ranking systems rather than scoring them in isolation sidesteps both the need for calibrated scores and the combinatorial cost of exhaustive pairwise comparison.
A ranking is, however, more useful when it also indicates whether a system over-merges or over-splits.
Without gold labels, the two failure modes require different evidence: over-merging is visible within a cluster, while over-splitting can only be detected by searching outside it.
%
Our framework evaluates the two axes with separate LLM judgement tasks.

A growing body of work shows that LLMs are dependable annotators for subjective semantic judgements.
%
For instance, \citet{calderon2025alttest} gives a statistical framework under which closed-source models can justifiably replace human
annotators with only 50--100 validated examples.
%
%
Within clustering, a line of work uses LLM judgments \textit{before} or \textit{during} clustering to improve a system~\cite{zhang2023clusterllm,viswanathan2024fewshot,huang2025clustering}, rather than to evaluate it. ProxAnn~\cite{hoyle2025proxann} validates LLM proxies for
clustering quality against human judgement, but within a single system. We build on
this evidence and extend the LLM-as-a-judge paradigm to the comparative setup ---
ranking competing systems --- and to obtain finer-grained, diagnostic metrics.

Given $M$ clustering systems over the same corpus, \methodName{} (i)~samples a small subset of items uniformly or, optionally, weighted by inter-system disagreement, (ii)~asks an LLM judge to assess each sampled item along the precision and recall dimensions, and (iii)~aggregates the verdicts into a per-system \textit{good-rate}  -- the fraction of sampled items on which the judge
detects no error -- from which pairwise significance tests yield a reference-free ranking. The full pipeline is depicted in \cref{fig:pipeline}.


Our contributions are threefold:
\begin{itemize}
    \item \textbf{A reference-free decomposition:} We
formalize clustering quality as two prompt-based judgement tasks --- precision
(cluster coherence) and recall (cluster completeness) --- that require no gold
labels, revealing which failure mode dominates for each system.
\item \textbf{Cost decoupled from cluster size:} The judge sees only a fixed number $k$
of neighbours per item, and only a small sample of $n \ll N$ items is judged, so
evaluation does not become more expensive as clusters grow. In practice, evaluating
roughly 5--10\% of the corpus suffices to recover the full system ranking.
\item \textbf{Empirical validation:} The judge's good-rates recover label-based rankings
across six dataset families (covering different clustering criteria, like intent and topic) and a pool of ten clustering systems, for two backbone
judges.
\end{itemize}

Our rankings agree with those induced by $\mathrm{B}^3$ at Kendall $\tau{=}0.76$ for
precision and $\tau{=}0.57$ for recall -- against $0.25$/$0.22$ for a geometric
silhouette proxy. 
Under
controlled injected faults, each axis responds to the failure mode it targets,
confirming that the decomposition is diagnostic. Recall is the harder axis, but its
fidelity grows with how far apart the systems truly are, and the residual
disagreements fall on clusters whose correct granularity is genuinely ambiguous ---
cases where two human annotators disagree as well.
When a single ordering is needed, the precision/recall good-rates recombine into one score that tracks aggregate gold metrics ($\tau{=}0.73$ against NMI).



\section{Related Work}
\label{sec:related}

\subsection{Clustering Evaluation}
Standard external evaluation metrics assign a single aggregate score to a partition by comparing it to a gold labelling. 
NMI~\cite{strehl2002nmi}, ARI~\cite{hubert1985ari}, and V-measure~\cite{rosenberg2007vmeasure} are widely used~\cite{zaki2020datamining,muennighoff2023mteb}; \bcubed{}~\cite{bagga1998bcubed} was shown by \citet{amigo2009comparison} to satisfy a set of formal constraints that other metrics violate. All of them require gold labels, which are expensive to obtain and inherently tied to the corpus they were collected on. Label-free geometric proxies such as the silhouette score~\cite{rousseeuw1987silhouette} avoid labels but capture spatial structure rather than semantic coherence (\cref{sec:results-silhouette}).
We use \bcubed{} as the gold reference for the judge, since its precision and recall
components align with our two tasks, and silhouette as a reference-free baseline
(\cref{sec:setup-metrics}).

A separate line of work addresses evaluation in the comparative setting. ABCDE~\cite{vanstaden2024abcde} and its underlying pointwise metrics~\cite{vanstaden2024pointwise}
evaluate pairs of systems by sampling item-pair judgements where the systems disagree.
ABCDE relies on human judgement and its per-item
cost scales with cluster size. Our framework also weights sampling toward disagreement,
but is fully automated and decouples cost from cluster size (\cref{sec:cost}).

\subsection{LLMs as Evaluators}
Using LLMs to evaluate model outputs is now an established paradigm. \citet{zheng2023judging} show strong LLM judges align closely with human preferences on open-ended tasks, \citet{calderon2025alttest} give a statistical test for when an LLM judge may justifiably replace human annotators, and G-Eval~\cite{liu2023geval} demonstrates that chain-of-thought prompting improves LLM-based evaluation.
The work closest to ours in applying LLM-as-a-judge to clustering is
ProxAnn~\cite{hoyle2025proxann}, which validates LLM proxies for topic-model and
document-clustering evaluation via rank correlation with human judgements. \methodName{} differs from related work in two aspects.
First, it has a different judgement task, focusing on failure models like precision or recall, rather than on the fit between documents and topics.
Second, it can assess more than one clustering at a time, being a ranking algorithm that works cross-system.
To our knowledge, no prior method is reference-free and ranking competing
clustering systems on external metrics. We therefore use the
label-free silhouette score as our reference-free baseline.

\subsection{LLMs for Clustering}
A complementary line of work uses LLMs to produce or improve clusterings.
ClusterLLM~\cite{zhang2023clusterllm} uses pairwise/triplet LLM queries as soft supervision for the clustering algorithm; we adopt its embedding-and-clustering pipeline (Instructor embeddings~\cite{su2023instructor}, standardization, agglomerative clustering) to construct the systems under evaluation.
SPILL~\cite{lin2025spill} and LUMI~\cite{lin2026lumi} show that 7--9B models match GPT-3.5 on intent clustering.
\citet{stammbach-etal-2023-revisiting} and \citet{yang-etal-2025-llm} explore topic generation and human-to-model agreement. Similarly, \cite{brady-islam-2026-iterative} uses LLM to generate and assign topic labels.
More recently, \citet{islam-2026-reasoning} uses an LLM to iteratively refine unsupervised text clusters through reasoning over cluster contents.
The aforementioned methods all place the LLM \textit{before} or \textit{during} clustering, in order to
shape the partition; \methodName{} places it \textit{afterwards}, as an
evaluator of clusterings that already exist. 

\section{Proposed Method}
\label{sec:framework}

\paragraph{Notation.}
Let $T$ be a corpus of $N$ items and let $A_1, \ldots, A_M$ be $M$ clustering
systems, each partitioning $T$ into non-overlapping clusters. Following \citet{vanstaden2024abcde}, we write $A_m(i)$
for the cluster containing item $i$ under system $A_m$, $K_m$ for the number of
clusters produced by $A_m$, and $\bar{X}_m = N/K_m$ for the average cluster size.
Throughout, $k$ denotes the number of sampled neighbours shown to the judge per
item, with $k \ll \bar{X}_m$.

\paragraph{Overview.} \methodName{} is a multi-stage pipeline: it samples items efficiently, poses two separate tasks to an LLM judge, and aggregates the resulting verdicts into a ranking of the clustering systems along the axis of precision and recall.
Crucially, we never use gold clustering labels to decide which system is better; gold labels are used only (i)~to validate the judge in controlled experiments, and (ii)~to construct and verify the few-shot examples.
This allows the framework to rank systems on any unlabelled corpus, where gold-based metrics cannot be computed.
In the remainder of this section we detail each component of the pipeline, which is depicted in \cref{fig:pipeline}.

\begin{figure*}[t]
\centering
\small
\begin{minipage}[t]{0.48\textwidth}
\centering
\textbf{Precision: is the cluster coherent?}\\[3pt]
\fbox{\begin{minipage}[t]{0.93\linewidth}
\textbf{Target $i$:} ``I want to top up by cheque''\\[3pt]
\textbf{Sampled cluster-mates ($k$ from $A_m(i)$):}
\begin{itemize}[nosep,leftmargin=1.2em]
  \item ``Is there a way to use a cheque to top up my account?''
  \item ``How do I top up with a cheque?''
  \item ``Is it possible to top up using a cheque?''
\end{itemize}
\vspace{3pt}
\textbf{Judge:} do all items share one intent?\\
$\rightarrow$ \textbf{not mixed} (coherent cluster, no precision error)
\end{minipage}}
\end{minipage}\hfill
\begin{minipage}[t]{0.48\textwidth}
\centering
\textbf{Recall: is the cluster complete?}\\[3pt]
\fbox{\begin{minipage}[t]{0.93\linewidth}
\textbf{Target $i$:} ``What is the exchange looking like?''\\[3pt]
\textbf{Own-cluster context ($k$ from $A_m(i)$):}
\begin{itemize}[nosep,leftmargin=1.2em]
  \item ``Do you charge a fee on currency exchange?''
  \item ``Where do I go to change GBP?''
\end{itemize}
\textbf{Nearest items in other clusters ($k'$ candidates):}
\begin{itemize}[nosep,leftmargin=1.2em]
  \item ``what is the exchange rate?''
  \item ``What is the exchange rate like?''
\end{itemize}
\vspace{3pt}
\textbf{Judge:} should the candidates have been in $i$'s cluster?\\
$\rightarrow$ \textbf{yes} (wrongly split, a recall error)
\end{minipage}}
\end{minipage}
\caption{The two judgement tasks on real Banking77 items. \textbf{Precision} shows the
judge a target $i$ and $k$ of its neighbors and asks whether they share one intent
(here they do: no error). \textbf{Recall} additionally shows the $k'$ nearest items
that the system placed in other clusters and asks whether they should have been
grouped with $i$ (here they should: a recall error). Decisions are binary Y/N.}
\label{fig:tasks}
\end{figure*}

\subsection{Judgment Tasks}
We measure the performance of a clustering system across two dimensions: \textbf{precision} and \textbf{recall}.
Our two tasks mirror the \bcubed{} decomposition. B$^3$P measures what fraction of a cluster shares the gold label (coherence), B$^3$R measures what fraction of the gold class is gathered together (completeness). We approximate the same signal without labels by posing each as a binary LLM judgement.

For each sampled item $i \in T$ and each system $A_m$, the LLM judges two complementary binary questions, one per evaluation dimension. For each, we define the \emph{good-rate} of a system as the fraction of sampled items for which the judge does not detect an error; a higher good-rate indicates better quality on that dimension.
  
\subsubsection{Precision: cluster coherence}
\label{sec:precision-task}
The precision dimension asks whether a cluster's member share the same topic or intent.\footnote{This task can be seen as an LLM-automated analogue of the word-intrusion task introduced by \citet{chang2009reading} to evaluate topic coherence via human judgements.} For a system
$A_m$ and a sampled item $i$, we randomly draw $k$ members of $A_m(i)$ and present them
to the LLM judge alongside $i$ (\cref{fig:tasks}, left; exact prompt in
\cref{fig:prompt-precision}). The judge decides whether the cluster is coherent (all
shown items share the same topic or intent) or mixed, returning a binary verdict. A system that over-merges distinct topics produces mixed clusters and receives a lower precision good-rate.

\subsubsection{Recall: cluster completeness}
\label{sec:recall-task}
The recall task measures cluster completeness: whether a system gathers all items
that belong with $i$ into $i$'s cluster, or leaves some of them scattered in other
clusters. For a system $A_m$ and a sampled item $i \in T$, we retrieve the $k'$ items
most similar to $i$ that $A_m$ placed
outside its cluster $A_m(i)$. Similarity is computed using the same embedding space across all systems (Instructor-large).  We then present them to the judge together with $k$ members
of $A_m(i)$, drawn at random, that establish $i$'s topic (\cref{fig:tasks}, right;
exact prompt in \cref{fig:prompt-recall}). 
The judge decides whether the external candidates express the same topic as $i$ and should have been clustered with it. A system that over-splits coherent groups receives a lower recall good-rate.


\subsection{Item Sampling}
\label{sec:scoring}
We study two item sampling strategies. The first (default) strategy is to sample uniformly.
The second strategy, which we call \weightedSampling, follows the intuition that not every item is equally informative for comparing systems. Indeed, items that all systems cluster identically provide no discriminative signal.
Therefore, we assign to each item $i \in T$ a weight that reflects
how much the $M$ systems differ on $i$'s cluster membership. We measure pairwise system agreement on $i$ via the Jaccard
index~\cite{jaccard1912distribution} and define:
\begin{equation}
  w(i) \;=\; 1 - \binom{M}{2}^{\!-1} \sum_{m < m'} J\big(A_m(i),\, A_{m'}(i)\big),
  \label{eq:weight}
\end{equation}
where $J(X,Y)=\lvert X\cap Y\rvert / \lvert X\cup Y\rvert$  is the Jaccard overlap between the sets of items that share $i$'s cluster under two systems. Items with $w(i){\approx}1$ are placed with entirely different neighbours by
different systems, while items with $w(i){\approx}0$ are clustered identically
everywhere.

From these weights, we draw a small evaluation set of $n \ll N$ items using one of two strategies. The uniform strategy samples $n$ items uniformly at random
from $T$, regardless of weight. The \weightedSampling strategy instead samples items without
replacement with probability proportional to $w(i)$, so contested items (those the
systems cluster most differently) are
over-represented, while confident items retain a non-zero chance of being drawn. We
expect \weightedSampling sampling to separate pairs of systems more efficiently at a fixed
budget, and verify this in
\cref{sec:results-adversarial}.

\subsection{Systems Ranking}
\label{sec:aggregation}

The reference-free ranking for each dimension is obtained directly from the per-system
good-rates: we order the $M$ systems by their good-rate (computed
separately for precision and recall). To quantify how cleanly this ranking is resolved,
we additionally test each of the $\binom{M}{2}$ system pairs with a paired McNemar test
on the items both systems judged, and report $S$, the number of pairs whose good-rates
differ significantly ($p<0.05$). This helps identify how many pairs are clearly distinguishable in performance.
\subsection{Efficiency Analysis}
\label{sec:cost}
As clusters grow large, exhaustive pairwise evaluation becomes impractical. ABCDE~\cite{vanstaden2024abcde}, for instance, characterizes each item against all other members of its cluster, so the computational cost per item scales linearly with cluster size. 
%
Our method instead shows the judge only $k$ sampled neighbors per item (and additional $k'$
items per cluster for recall, sampled as external candidates), and evaluates a sampled sub-population of $n \le N$, for a total computational cost of $O(n\,(k+k')) = O(n\cdot 2k) = O(nk)$, decoupled from cluster size. 

\section{Experimental Setup}
\label{sec:setup}

\subsection{Datasets and Clustering systems}
Following previous clustering-benchmark and text-clustering
work~\cite{gu2009local,muennighoff2023mteb,zhang2023clusterllm,viswanathan2024fewshot,huang2025clustering,lin2025spill}, we evaluate on six public benchmarks spanning intent detection, news articles 
and community questions: Banking77~\cite{casanueva2020banking77}, a collection of 13k banking intent utterances across 77 classes; CLINC150~\cite{clinc150}, covering 150 intent classes;
MASSIVE~\cite{fitzgerald2023massive}, 16.5k English virtual-assistant utterances labelled with both 18 scenarios and 60 intents;
MTOP~\cite{li2021mtop}, 19.7k English task-oriented utterances labelled with both 11 domains and 113 intents;
20\,Newsgroups~\cite{Lang95} which has 20 topic categories;
and 25 StackExchange~\cite{muennighoff2023mteb} test sets of post titles across diverse topics. As both MASSIVE and MTOP provide a coarse and a fine labelling of the same sentences, we evaluate each labelling as a separate dataset. More details are in \cref{app:setup-details} (\cref{tab:datasets}).
The full corpora are used for clustering evaluation, excluding only the sentences used for the few-shot examples (<0.001\% of the dataset size).
Results are micro-averaged across all 32 evaluation corpora (1 each for Banking77, CLINC150, and 20\,Newsgroups, 2 for MTOP and MASSIVE, plus 25 StackExchange sets).
We compare across 10 clustering systems: 2 algorithms $\times$ 5 embedding models (see \cref{app:setup-details} for details). 

\subsection{Evaluation Metrics}
\label{sec:setup-metrics}
\paragraph{Gold-reference metrics.} We characterize each clustering
system with B-cubed
precision/recall (\bcp{}/\bcr{}). For an item $i$, \bcp{} is the fraction of $i$'s
predicted cluster-mates that share its gold label (purity), and \bcr{} the fraction of
$i$'s gold class-mates that are placed in its predicted cluster (completeness); the
corpus scores average these over all items. Because \bcp{} and \bcr{} align
one-to-one with our precision and recall tasks, they are the natural gold targets
against which the judge is validated. We additionally report NMI as a standard aggregate reference in \cref{app:combine}.

\paragraph{Ranking-agreement metrics.}
Following ProxAnn~\cite{hoyle2025proxann}, we quantify agreement
between our reference-free ranking and the external-metric ranking with Kendall $\tau$~\cite{kendall1938}. We additionally report Pearson $r$ in \cref{app:pearson} for a complementary view, as it captures whether the good-rate scores remain linearly correlated with the gold values regardless of rank order. As a measure of discriminative power, we also report $S$, the number of system pairs separated at $p<0.05$.

\subsection{Judge and Hyperparameters}
\label{sec:setup-hyperparams}
\paragraph{Judge model.} All judgements use Claude Sonnet~4.5 at
temperature~$0$ for reproducibility. To test robustness to the judge, we additionally
re-run the framework with GPT-OSS-20B~\citep{openai2025shengjia} and compare the induced rankings (\cref{sec:results-judge}).
We describe prompt engineering in~\cref{app:prompts}.

\paragraph{Infrastructure.} Both judges were accessed through the Amazon Bedrock
API: Claude Sonnet~4.5 (parameter count undisclosed) and GPT-OSS-20B (21B
parameters). The embedding models (22M--600M parameters) and the clustering
algorithms were run on a single NVIDIA T4 GPU (AWS \texttt{ml.g4dn.xlarge}).

\paragraph{Sampling and budget.} We build both the uniform and \weightedSampling samplers with a single seed ($42$) for the scaled experiments. The synthetic-fault validation
(\cref{sec:results-synthetic}) instead averages over three seeds. Per corpus, we cap each task at $5{,}000$ judged items per system. Within each task, the judge sees $k{=}5$ in-cluster neighbours; the recall task
additionally shows the $k'{=}5$ nearest out-of-cluster candidates, ranked by cosine similarity.

\section{Validation under a Controlled Setting}
\label{sec:results-synthetic}

\begin{table}[t]
\centering
\small\setlength{\tabcolsep}{5pt}
\begin{tabular}{@{}lccc@{}}
\toprule
Injected fault & $\Delta$good-rate & Sig. & $\Delta$B$^3$ \\
\midrule
\multicolumn{4}{@{}l}{\textbf{Precision} (merges; vs B$^3$P)}\\
\sys{gt\_mixed}           & $-31.7$ & 3/3 & $-23$ \\
\sys{gt\_mixed\_adjacent} & $-12.6$ & 3/3 & $-26$ \\
\midrule
\multicolumn{4}{@{}l}{\textbf{Recall} (over-splits; vs B$^3$R)}\\
\sys{gt\_split}          & $-19.9$ & 3/3 & $-26$ \\
\sys{gt\_split\_semantic} & $-7.1$  & 3/3 & $-20$ \\
\bottomrule
\end{tabular}\caption{Synthetic-fault validation on Banking77 (3 seeds),
relative to the unperturbed \sys{gt\_clustering}. 
System descriptions in \cref{sec:setup-synthetic} (\cref{tab:v12_systems}).
Precision faults merge gold clusters
(\sys{gt\_mixed}: unrelated clusters; \sys{gt\_mixed\_adjacent}: most similar
clusters); recall faults over-split gold clusters (\sys{gt\_split}: random halves;
\sys{gt\_split\_semantic}: embedding-coherent halves).
$\Delta$good-rate: drop in the
fraction of clusters judged fault-free (pp; larger $=$ fault more visible). Sig.:
seeds with McNemar $p<0.05$. $\Delta$B$^3$: parallel drop in the matched external
metric (B$^3$P for precision, B$^3$R for recall; pp).}
\label{tab:synthetic}
\end{table}

We first validate our framework under controlled synthetic conditions by injecting controlled faults into the gold partition, following~\citet{hoyle2025proxann} (for details see
\cref{sec:setup-synthetic}).
Starting from the unperturbed gold clustering
\sys{gt\_clustering}, we evaluate two faulty systems per task. \sys{gt\_mixed} and \sys{gt\_mixed\_adjacent} lower precision. \sys{gt\_split} and \sys{gt\_split\_semantic} lower recall. \cref{tab:v12_systems} in \cref{sec:setup-synthetic} reports more details on the systems. As a result, a reliable judge's good-rate
(the fraction of clusters judged not-mixed) should drop relative to
\sys{gt\_clustering}, mirroring the drop in B$^3$ metrics.

%
The results in \Cref{tab:synthetic} show that \methodName behaves as expected: In the precision task, it flags the fault most strongly for \sys{gt\_mixed}, where the merged clusters are far apart in embedding space and thus unlikely to share meaning. For \sys{gt\_mixed\_adjacent}, where the merged clusters are near-neighbours likely to share intent, the good-rate drop is smaller.\footnote{A plausible explanation for the smaller drop is that semantically similar items remain coherent to a semantic judge and are therefore much harder to detect than merges of unrelated clusters.} However, it is still consistent with the metric ranking, demonstrating that the judge is reliable even for these more subtle faults. The same holds for recall.

\section{Results}
\label{sec:results}

Our central claim is that the reference-free judge ranks clustering systems consistently with the gold-standard external metric.
We run the full framework on Banking77, CLINC150, 20\,Newsgroups, MTOP, MASSIVE and the 25 StackExchange test corpora, ranking a pool of 10 clustering systems (see \cref{app:setup-details}). This corresponds to $\binom{10}{2}{=}45$ pairwise comparisons per dataset. Unless specified otherwise, main results use uniform sampling.
\cref{tab:scale_main} reports the agreement between the judge's good-rate ranking and
the matched external metric (B$^3$P for precision, B$^3$R for recall).

\begin{table}[t]
\centering
\small\setlength{\tabcolsep}{3pt}
\resizebox{\columnwidth}{!}{%
 \begin{tabular}{@{}llcc@{}}
  \toprule
  Task & Dataset & $S$ & $\tau$ [95\% CI] \\
  \midrule
  \multirow{9}{*}{Precision}
   & Banking77      & 44.0 & $+0.82$ \tiny{[$+0.55,+1.00$]} \\
   & CLINC150       & 44.0 & $+1.00$ \tiny{[$+1.00,+1.00$]} \\
   & StackExchange  & 38.7 & $+0.74$ \tiny{[$+0.62,+0.86$]} \\
   & 20\,Newsgroups & 41.0 & $+0.96$ \tiny{[$+0.79,+1.00$]} \\
   & MASSIVE-Int.   & 30.0 & $+0.82$ \tiny{[$+0.49,+1.00$]} \\
   & MASSIVE-Scen.  & 43.0 & $+0.56$ \tiny{[$+0.03,+0.90$]} \\
   & MTOP-Int.      & 41.0 & $+0.82$ \tiny{[$+0.37,+1.00$]} \\
   & MTOP-Dom.      & 42.0 & $+0.82$ \tiny{[$+0.45,+1.00$]} \\
  \rowcolor{gray!15}  \cellcolor{white} & \textbf{Average} & 39.1 & $\mathbf{+0.76}$ \tiny{[$+0.64,+0.86$]} \\
  \midrule
  \multirow{9}{*}{Recall}
   & Banking77      & 40.0 & $+0.51$ \tiny{[$-0.03,+1.00$]} \\
   & CLINC150       & 43.0 & $+0.64$ \tiny{[$+0.20,+1.00$]} \\
   & StackExchange  & 40.2 & $+0.58$ \tiny{[$+0.42,+0.73$]} \\
   & 20\,Newsgroups & 39.0 & $+0.60$ \tiny{[$+0.24,+0.85$]} \\
   & MASSIVE-Int.   & 43.0 & $+0.81$ \tiny{[$+0.52,+1.00$]} \\
   & MASSIVE-Scen.  & 40.0 & $+0.47$ \tiny{[$+0.00,+0.85$]} \\
   & MTOP-Int.      & 43.0 & $+0.69$ \tiny{[$+0.31,+0.95$]} \\
   & MTOP-Dom.      & 43.0 & $+0.02$ \tiny{[$-0.45,+0.53$]} \\
  \rowcolor{gray!15}  \cellcolor{white} & \textbf{Average} & 40.5 & $\mathbf{+0.57}$ \tiny{[$+0.44,+0.69$]} \\
  \bottomrule
 \end{tabular}%
}
\caption{Ranking fidelity using uniform sampling. $S$: mean number of significantly separated system pairs (of $45$); $\tau$: Kendall correlation of the judge good-rate ranking and the matched
external metric (B$^3$P for precision, B$^3$R for recall). \textbf{Average:} 
micro-average, weighted by the number of sets. 95\% bootstrap CIs calculated by resampling the 10 systems.
}
\label{tab:scale_main}
\end{table}

\paragraph{Precision.}
  In the precision task, \methodName recovers the gold B$^3$P
  ordering near-perfectly on the two intent
  benchmarks and on 20~Newsgroups, and strongly on the harder StackExchange family,
  where almost all $45$ system pairs are separated at $p<0.05$. Since $\tau$ is a signed rank correlation, centred at $0$ for an unrelated ordering, even the mid-range values here reflect substantive recovery rather
  than chance agreement: the judge reconstructs the label-based order without ever seeing a label.

\begin{table}[t]
\centering
\small\setlength{\tabcolsep}{6pt}
\begin{tabular}{@{}lcccc@{}}
\toprule
 & \multicolumn{2}{c}{Precision} & \multicolumn{2}{c}{Recall} \\
\cmidrule(lr){2-3}\cmidrule(lr){4-5}
Separation tercile & $\overline{\Delta}$ & $\tau$ & $\overline{\Delta}$ & $\tau$ \\
\midrule
Low (tightest)   & $0.07$ & $0.72$ & $0.07$ & $0.37$ \\
Mid              & $0.10$ & $0.73$ & $0.15$ & $0.63$ \\
High (separated) & $0.18$ & $0.84$ & $0.30$ & $0.72$ \\
\midrule
corr$(\tau,\overline{\Delta})$ & \multicolumn{2}{c}{$r{=}0.36$, $p{=}0.07$} & \multicolumn{2}{c}{$r{=}0.48$, $p{=}0.01$} \\
\bottomrule
\end{tabular}
\caption{Ranking fidelity by \textbf{average pairwise separation}
$\overline{\Delta}=\mathrm{mean}_{i<j}|b_i-b_j|$ of the external metric across the ten
systems (corpora split into separation terciles; uniform sampling, per-corpus $\tau$
averaged in each tercile).
\label{tab:separation}
}
\end{table}

\paragraph{Recall.}
Recall ranking is weaker ($\tau{=}0.57$), reflecting the inherent difficulty of the task rather than judge failure.
Declaring a cluster \textit{not} complete is a more difficult decision: the cluster must be coherent, but the out-of-cluster candidates retrieved for comparison must reveal an over-split. 
A ``good'' judgement depends both on the clustering and on retrieving suitable candidates to test it against. 
On Banking77, the synthetic injected over-splits are detected in all seeds just like injected merges (\cref{tab:synthetic}), while real-system recall, is among the weakest (\cref{tab:scale_main}). This confirms the dependency on clusters' quality.
However, the task results' are still consistent, as ranking fidelity tracks how far apart the systems really are. Binning corpora by the average pairwise separation of B$^3$R (\cref{tab:separation}), recall $\tau$ grows significantly with more separated systems, and separation varies widely across corpora (\cref{app:setup-details}).
Recall task is strong where systems differ ($\tau{=}0.72$). The weakest case, MTOP-Domain
($\tau{=}0.02$), is a near-tie rather than a judge failure. Its coarse partition leaves
all systems near-complete (mean B$^3$R $0.87$, the highest of the 32 corpora) and barely
separated ($\overline{\Delta}{=}0.07$, among the three smallest), thus reducing the ranking noise.
The wide bootstrap intervals (e.g.\ Banking77, $[-0.03,+1.00]$) reflect this near-tie structure rather than judge instability (see \cref{app:bootstrap} for a leave-one-out analysis).

  \paragraph{Aggregate ranking.}
Practitioners often need a single system ordering. Taking the geometric mean of the precision and recall good-rates and ranking by it yields Kendall $\tau{=}0.64$ ($r{=}0.81$) against \bcf{} and $\tau{=}0.73$ ($r{=}0.86$) against NMI. The combined score thus approximates aggregate gold metrics while the per-axis scores remain available for diagnosis (see Appendix \ref{app:combine} for details).

\subsection{Sampling Strategy and Data Efficiency}
\label{sec:results-adversarial}
\begin{table}[t]
\centering
\small\setlength{\tabcolsep}{4pt}
\begin{tabular}{@{}llcc@{}}
\toprule
Task & Metric & Pairwise (2 sys) & Systems pool (10 sys) \\
\midrule
\multirow{2}{*}{Precision}
 & $|\Delta$gr$|$ & $0.139$ (\textbf{+.020}) & $0.103$ (\textbf{+.002}) \\
 & power         & $0.720$ (\textbf{+.060})  & $0.670$ (\textbf{+.030}) \\
\midrule
\multirow{2}{*}{Recall}
 & $|\Delta$gr$|$ & $0.112$ (\textbf{+.007}) & $0.132$ ($-.004$) \\
 & power         & $0.660$ (\textbf{+.040})  & $0.690$ ($-.020$) \\
\bottomrule
\end{tabular}
\caption {Disagreement-weighted vs.\ uniform sampling, at a representative budget of $n{=}500$
judged items per system. Values show  \weightedSampling performance; parentheses show difference from uniform ($\Delta=$dis.weight$-$uni). Bold: positive $\Delta$ and detection power $P(p{<}0.05)$. Full results in Appendix (\cref{tab:scale_gap}).}
\label{tab:scale_gap_main}
\end{table}
\paragraph{Disagreement-weighted sampling.} A natural way to spend a fixed judgement budget more efficiently is to concentrate it on
the items the systems disagree about most. Our \weightedSampling sampler
(\cref{eq:weight}) draws item $i$ with probability proportional to the
disagreement between the clustering systems pool.

We now verify whether this helps at the systems pool level.
From \cref{tab:scale_gap_main}, \weightedSampling sampling
gives no advantage over uniform for the full systems pool. The reason is
averaging: with $M{=}10$ systems the weight $w(i)$ averages
$\binom{10}{2}{=}45$ pairwise agreements, so an item that sharply separates one pair is
diluted by the $44$ other pairs that may agree on it. Empirically, the resulting weights
are nearly flat. A near-uniform weight cannot reshape the sample, so the systems pool
ranking is essentially unchanged. 

\paragraph{Data efficiency.}
When comparing only two systems, the weight is no longer diluted across 45 pairs, and the advantage of \weightedSampling becomes clear.
We verify this by evaluating a subset of (dataset, system-pair) combinations per task, sampled randomly across all systems. 
Full results are reported in Appendix.
In both tasks, \weightedSampling outperforms uniform.
Looking at results for different sample sizes (\Cref{tab:scale_gap}), power plateaus around 500-1000 items per system. 
In line with this, $\tau$ stabilizes by ${\sim}5\%$ of the corpus while power reaches $80\%$ by ${\sim}10\%$ (\cref{fig:downsample_adv}).
We also highlight the difference on clearly separated pairs ($|\Delta\text{B}^3|{\ge}0.05$), where \weightedSampling detects the gap more efficiently than uniform sampling (\cref{tab:scale_gap}).
These results suggest a two-stage protocol. First, all $M$ systems are ranked with a
uniform sample. Second, the most contested pairs (adjacent in the ranking, but not significantly separated by the McNemar test) are re-evaluated with an additional sample drawn with \weightedSampling, computed for that pair alone. Both stages are supported by our
results individually (uniform sampling more efficient for M>>2, \weightedSampling for M=2).
However, we leave the evaluation of the full protocol to future work. An additional test could be 
taking the maximum rather than the mean disagreement over pairs, so that an item
contested by any single pair is up-weighted, or by restricting the average to the
pairs closest in a preliminary ranking.

\subsection{Qualitative Analysis}
\label{sec:results-qualitative}
To understand the nature of the residual disagreement, we inspect the precision instances where the judge and the gold labelling disagree. \Cref{app:qualitative} lists representative cases and the judge's reasoning.

Across datasets, these disagreements do not appear to be judge errors, but the result of hard instances whose correct granularity is ambiguous. The two annotators (human and LLM) draw the topic boundary at different, but individually reasonable, granularity. This finding resonates with the good-rates in \cref{sec:results-synthetic}, which dropped for semantically-ambiguous faults. Because these disagreements concentrate on near-ties, they rarely re-order systems that are actually separated in quality. This is why a Kendall $\tau$ below $1$ is still a strong signal: the ties the judge cannot resolve coincide with the ties the external metric cannot resolve either, and pairs that carry a real quality gap are ranked consistently (\Cref{tab:scale_main}).
This aligns with \citet{islam-2026-reasoning}, who show that LLMs reason over semantic content rather than embedding geometry, explaining why our judge's disagreements concentrate on genuinely ambiguous boundaries.

\subsection{Comparison to a Geometric Proxy}
\label{sec:results-silhouette}
We also investigate whether the silhouette score~\cite{rousseeuw1987silhouette}, a cheap geometric proxy that rates cluster compactness from embedding geometry alone, can serve as an alternative to LLM judges.
The results in \Cref{tab:silhouette} show that silhouette achieves $\tau{=}0.25$/$0.22$ on precision/recall, far below the LLM judge's $\tau{=}0.76$/$0.57$.
This is expected, as the silhouette score measures spatial compactness, while the LLM considers semantic structure that the embedding geometry alone does not capture.

\begin{table}[t]
\centering
\small\setlength{\tabcolsep}{5pt}
\begin{tabular}{@{}lcc@{}}
\toprule
Comparison & $\tau$ & $r$ \\
\midrule
\multicolumn{3}{@{}l}{\textbf{Precision} (vs B$^3$P)}\\
Silhouette      & $0.25\pm0.22$ & $0.32\pm0.24$ \\
LLM good-rate   & $\mathbf{0.76\pm0.20}$ & $\mathbf{0.90\pm0.13}$ \\
\midrule
\multicolumn{3}{@{}l}{\textbf{Recall} (vs B$^3$R)}\\
Silhouette      & $0.22\pm0.15$ & $0.27\pm0.20$ \\
LLM good-rate   & $\mathbf{0.57\pm0.24}$ & $\mathbf{0.77\pm0.25}$ \\
\bottomrule
\end{tabular}
\caption{Silhouette vs.\ the LLM judge as reference-free ranking proxies, on both
axes. $\tau$/$r$: agreement of each proxy's per-system scores with
the matched gold external metric (B$^3$P for precision, B$^3$R for recall).}
\label{tab:silhouette}
\end{table}

\subsection{Judge model ablation}
\label{sec:results-judge}

\begin{table}[t]
\centering
\small
\setlength{\tabcolsep}{4pt}
\begin{tabular}{@{}llcc@{}}
\toprule
Task & Judge & $\tau$ & agree ($\kappa$) \\
\midrule
\multirow{2}{*}{Precision}
 & Sonnet\,4.5   & $+0.76$ & \multirow{2}{*}{$76.9\%$ ($0.48$)} \\
 & GPT-OSS-20B   & $+0.77$ &  \\
\midrule
\multirow{2}{*}{Recall}
 & Sonnet\,4.5   & $+0.57$ & \multirow{2}{*}{$69.9\%$ ($0.37$)} \\
 & GPT-OSS-20B   & $+0.64$ &  \\
\bottomrule
\end{tabular}\caption{Judge-model robustness. Ranking fidelity ($\tau$ by dataset) of each judge against the matched external metric,
and inter-judge agreement (raw \% and Cohen's $\kappa$ on the YES/NO verdict)}
\label{tab:judge_robustness}
\end{table}
We verify that the rankings are not an artifact of the specific chosen judge model by re-running the framework with GPT-OSS-20B.
\Cref{tab:judge_robustness} reports ranking fidelity and inter-judge agreement.
Both judges recover essentially the same system ordering. The inter-judge agreement on individual items is $76.9\%$ ($\kappa{=}0.48$) for precision and $69.9\%$ ($\kappa{=}0.37$) for recall. 
While the two judges disagree on specific items, these disagreements distribute evenly across systems, preserving the relative ordering.
This is expected, because $\tau$ depends only on which system is better, not the absolute good-rate.
The lower recall $\kappa$ ($0.37$) indicates that completeness judgements are inherently more subjective than coherence ones: deciding whether a candidate should have been grouped with a target admits more ambiguity than deciding whether existing neighbors are coherent. Nonetheless, this item-level disagreement does not propagate to the system ranking, because it cancels in aggregation.

Overall, \methodName rankings are robust across judge models. The residual, item-level differences concentrate on the same instances identified in \cref{sec:results-qualitative}, which are inherently ambiguous.

\subsection{Human study}\label{sec:results-humanStudy}
As an additional validation, we collected two independent human annotations for 50 precision and 50 recall items, using the same prompts shown to the judge (see \Cref{app:humanStudy}). 
We find that the two annotators agree with each other on $74\%$ of precision tasks ($\kappa{=}0.48$) and $73\%$ of recall tasks ($\kappa{=}0.46$).
Judge-vs-human agreement is lower ($59\%$/$\kappa{=}0.18$ and $61\%$/$\kappa{=}0.22$), but most mismatches fall on items the annotators themselves disagree on: where both annotators agree, the judge matches their consensus $62$--$66\%$ of the time.
The disagreements again expose semantic ambiguity. For example, the StackExchange precision item
\textit{``Convexity and conditional von Neumann Entropy''}, grouped with
portfolio- and asset-pricing titles, was marked as a mixed cluster by both
annotators but coherent by the judge --- it spans quantitative finance and
quantum-information theory. Conversely, the recall target \textit{``How do I
calculate a time delta in Google Spreadsheets?''} paired with the candidate
\textit{``a script to convert dates to local timezone''} was judged the same
topic by both annotators but separate by the judge; both concern date/time
manipulation at different levels of specificity.

Overall, the inherent ambiguity in this task, as identified in Sections \ref{sec:results-qualitative} and  \ref{sec:results-judge}, suggests that the gap in the alignment of \methodName with the gold-standard might be largely due to subjective, ambiguous labels, and not a shortcoming of the judge ranking. 
Such ambiguous cases have no single correct label, and can be seen as a case of valid Human Label Variation \cite{plank-etal-2014-linguistically}, where one can question the assumption of sole correctness of the gold-standard.

\section{Conclusion}
\label{sec:conclusion}


We introduced \methodName{}, a reference-free framework that evaluates text-clustering
systems by casting quality as two prompt-based judgement tasks, precision and recall. 
Across six dataset families --- Banking77,
CLINC150, 20~Newsgroups, MTOP, MASSIVE and 25 StackExchange corpora --- and a pool of ten systems, the
good-rates recover the ranking induced by the matched gold metric at Kendall
$\tau{=}0.76$ for precision and $\tau{=}0.57$ for recall, using no labels at evaluation
time.
These correlations
are well above those reached by the silhouette coefficient ($\tau{=}0.25$/$0.22$), the standard
reference-free alternative, and hold across both backbone judges.


Judging the two axes independently also tells users \textit{how} a system fails, separating
the over-merge and over-split faults that aggregate scores conflate: in controlled
perturbation experiments, each good-rate drops in step with the metric it mirrors
(\cref{sec:results-synthetic}).
When a single ordering is
needed, their geometric mean recovers it ($\tau{=}0.64$ against \bcubed{}~F1, $\tau{=}0.73$
against NMI).

The framework is also efficient: the judge sees a fixed number $k$ of neighbours per item
regardless of cluster size, and judging 5--10\% of the corpus suffices. How that budget is
best spent depends on the size of the pool. 
Based on our findings, we recommend a
two-stage protocol: a uniform sample to rank the full pool, then a disagreement-weighted
sample over the surviving near-ties. 
Since gold labels are rarely available in practice, the
alternatives are geometric proxies, blind to the semantics of what was grouped, or investing
in annotation; \methodName{} requires neither, and is cheap enough to rerun during
development or as a corpus drifts.

Our analysis of the residual gap suggests that it results from inherent task-hardness, not a
limitation of \methodName{}. First, the lower recall average is driven by near-ties.
(\cref{tab:separation}). 
Second, the task has a low agreement ceiling: two human annotators agree on only 74\% of
precision items and 73\% of recall items.
The judge
remains below that level (\cref{sec:results-humanStudy}), making the distance to human
judgement, rather than to the gold labelling, the target to close in future work, alongside
selection criteria better suited to a large pool of systems.

\section*{Limitations}

While our study showed the significant potential of LLM-as-a-judge for ranking clustering systems, it is not without limitations.
First, our study is limited in scale. For our runs we used a single seed, two judge models (Claude Sonnet~4.5 and GPT-OSS-20B), and two clustering algorithms each with five different embeddings; broader coverage (more seeds, more judges, more clustering algorithms) would strengthen the robustness of our results.
Second, we did not explore the space of sampling strategies. We compare uniform sampling
against a single disagreement-weighted alternative, whose weight is one particular choice ---
the mean pairwise Jaccard distance.
We neither varied that weight nor assessed alternative selection criteria, such as the clustering- and difficulty-based samplers of
\citet{xu2024sublime}. Whether any of these recovers the ranking at a smaller judgement budget
remains open.
Moreover, the effectiveness of our proposal of a two-stage protocol (combining uniform and disagreement-weighted sampling), while supported by our results, remains to be empirically confirmed by future work.
Finally, additional explorations on the LLM prompting and the tasks formalization could lead to improved results, in particular on the recall axis.


\bibliography{references}

\appendix



\clearpage

\section{Dataset and System Details}
\label{app:setup-details}
\Cref{tab:datasets} summarises the six evaluation corpora.

\paragraph{Clustering systems.}
\label{sec:setup-systems}
We build the pool of clustering systems by varying two axes: the embedding model and
the clustering algorithm. We use five embedding models chosen to span the performance
range as widely as possible: a small Sentence-BERT encoder~\cite{reimers2019sbert}, two
Instructor variants~\cite{su2023instructor}, a strong encoder model
(BGE~\cite{xiao2023bge}), and a more recent LLM-based
Qwen3-Embedding~\cite{qwen3embedding2025}; together they form a near-monotone capacity
ladder (22M to 600M parameters). On top of each embedding we run two clustering
algorithms---free-$K$ agglomerative clustering (\cref{sec:setup-hyperparams}) and
UMAP~\cite{mcinnes2018umap} dimensionality reduction followed by
HDBSCAN~\cite{mcinnes2017hdbscan}, which infers the number of clusters.
This generates a ten-system systems pool $A_1,\ldots,A_{10}$, where none of the algorithms leverages the real number of classes. On average the systems span a wide gold-referenced range: NMI $0.65\pm0.05$, \bcp{}
$0.58\pm0.05$ and \bcr{} $0.53\pm0.10$ (mean\,$\pm$\,std across the ten systems, each
averaged over the 32 corpora). Within a single corpus, the best-to-worst gap averages
$0.22$ (NMI), $0.31$ (\bcp{}) and $0.43$ (\bcr{}), but how far apart the systems are
varies considerably across corpora. The gap ranges from $0.14$ to $0.64$ for NMI, from
$0.13$ to $0.70$ for \bcp{} and from $0.13$ to $0.78$ for \bcr{}. Systems are most
separated on CLINC150 for \bcp{} ($0.70$) and on several StackExchange sets for \bcr{}
(up to $0.78$). They are least separated on 20\,Newsgroups for \bcp{} ($0.13$) and on
MTOP-Domain for \bcr{}, where all systems are near-complete (\bcr{} $0.76$--$0.94$, mean
$0.87$, gap $0.18$).

\paragraph{Synthetic validation set.}
\label{sec:setup-synthetic}
To validate the judge under controlled conditions, we derive synthetic systems on
Banking77 by injecting a single known fault into the gold partition
(\cref{tab:v12_systems}). This mirrors the methodology of ProxAnn~\cite{hoyle2025proxann},
which also uses gold-derived conditions to measure LLM--gold-label agreement.

Our results in \Cref{tab:synthetic} revealed that the good-rate drop is smaller, when merged clusters are near-neighbours that are likely to share intent.
An explanation for the smaller drop is that semantically similar items remain coherent to a semantic judge and are  therefore much harder to detect than merges of unrelated clusters. This is an inherent trade-off of our approach: the judge evaluates semantic coherence rather than the gold label boundary, so faults that respect meaning but cross a label boundary are, by design, less visible.

\begin{table}[t]
\centering
\small\setlength{\tabcolsep}{4pt}
\resizebox{\columnwidth}{!}{%
\begin{tabular}{@{}lccl@{}}
\toprule
Dataset & Sent. & Classes & Domain \\
\midrule
\shortstack[l]{Banking77\\\cite{casanueva2020banking77}} & 13{,}069 & 77 & Bank intents \\
\shortstack[l]{StackExch.\\\cite{muennighoff2023mteb}} & 790{,}910 & varies & Post titles \\
\shortstack[l]{CLINC150\\\cite{clinc150}} & 22{,}500 & 150 & Multiple \\
\shortstack[l]{20NewsGroup\\\cite{Lang95}} & 5{,}242 & 20 & Multiple \\
\shortstack[l]{MASSIVE\\\cite{fitzgerald2023massive}} & 16{,}521 & 18 / 60 & Assistant \\
\shortstack[l]{MTOP\\\cite{li2021mtop}} & 19{,}723 & 11 / 113 & Assistant \\
\bottomrule
\end{tabular}%
}
\caption{Dataset characteristics. 
}
\label{tab:datasets}
\end{table}

\begin{table}[t]
\centering
\scriptsize\setlength{\tabcolsep}{3pt}
\begin{tabular}{@{}l ccccc p{2.6cm}@{}}
\toprule
System & \bcp{} & \bcr{} & \bcf{} & NMI & $K$ & Injected fault \\
\midrule
\sys{gt\_clustering} & 1.00 & 1.00 & 1.00 & 1.00 & 77 &
Ground truth. \\
\addlinespace
\sys{gt\_split} & 1.00 & 0.74 & 0.85 & 0.96 & 115 &
Half the classes split into two random clusters. \\
\addlinespace
\sys{gt\_split\_sem.} & 1.00 & 0.80 & 0.89 & 0.97 & 115 &
Half the classes split into embedding-coherent clusters. \\
\addlinespace
\sys{gt\_mixed} & 0.77 & 1.00 & 0.87 & 0.96 & 58 &
Half the clusters pair-merged at random (unrelated intents). \\
\addlinespace
\sys{gt\_mixed\_adj.} & 0.74 & 1.00 & 0.85 & 0.96 & 58 &
Half the clusters pair-merged with the closest neighbour cluster (related intents). \\
\bottomrule
\end{tabular}
\caption{Synthetic clustering systems on Banking77. External metrics are computed
against the gold labelling; $K$ is the number of clusters (gold has 77).}
\label{tab:v12_systems}
\end{table}

\section{Analysis of Bootstrap Intervals}
\label{app:bootstrap}
  The per-dataset intervals in \cref{tab:scale_main} resample the ten systems and are
  visibly wide on recall (e.g.\ Banking77, $[-0.03,+1.00]$). This results from the near-tie structure rather than any instability of the judge. 
  We perform a leave-one-system-out
  test that makes the mechanism explicit: dropping a well-separated system lowers
  $\tau$ (it was an anchor of the ordering), whereas dropping a near-tied system raises
  it, so the aggregate swings with which systems happen to be in the roster. On Banking77
  recall a single system moves $\tau$ by more than $\pm0.13$ either way. The occasional
  bootstrap draw whose $\tau$ touches $0$ is a small-sample artifact: because systems are
  resampled with replacement, a rare resample keeps only a handful of distinct systems
  dominated by a locally inverted near-tie pair, and one discordant pair then flips a
  rank correlation computed over so few points. Such draws are rare, and resamples of the
  well-ordered systems reach $\tau{=}1$, so the interval simply spans both extremes.

\section{Qualitative Disagreement Examples}
\label{app:qualitative}
\Cref{tab:qualitative} lists representative precision clusters on which the judge
and the gold labelling disagree, in both directions, together with a condensed
version of the judge's reasoning trace. In every case, the disagreement reflects a
reasonable difference in the granularity at which the topic boundary is drawn
rather than a judge error, supporting the argument in \cref{sec:results-qualitative}
that unresolved ties coincide with genuinely ambiguous clusters.

\begin{table*}[t]
\centering
\small
\renewcommand{\arraystretch}{1.25}
\begin{tabular}{@{}p{1.05cm}p{4.6cm}cc p{6.4cm}@{}}
\toprule
Corpus & Target item and cluster neighbours & Judge & Gold & Condensed judge reasoning \\
\midrule
\multicolumn{5}{@{}l}{\textbf{Judge not-mixed, gold mixed} (gold cuts the topic at a finer grain than the judge)}\\
\midrule
Banking77 &
\textbf{Can I choose when my card is delivered?} \newline
$\cdot$ Why hasn't my card been delivered? \newline
$\cdot$ I need my card right away. \newline
$\cdot$ Where do you deliver cards by mail? \newline
$\cdot$ My card hasn't arrived yet. What do I do? &
N & M &
Every item is a card-delivery inquiry: delivery timing, status, location and
urgency. They share the same underlying intent, so the cluster is coherent. (Gold
instead splits delivery scheduling from delivery-status tracking.) \\
\addlinespace
StackExch. &
\textbf{Seeking a translation for a specific use of the word ``claim''} \newline
$\cdot$ Learning correct spelling of Spanish words with accents \newline
$\cdot$ Replacing ``dessen'' with ``seine'' in a Camus translation \newline
$\cdot$ How do you express mild sympathy in Spanish? &
N & M &
All items are language-learning / translation questions from the same community;
although they span several languages, they share one topic domain, so the cluster
is not mixed. (Gold treats the different languages as distinct topics.) \\
\midrule
\multicolumn{5}{@{}l}{\textbf{Judge mixed, gold not-mixed} (gold merges at a coarser grain than the judge)}\\
\midrule
StackExch. &
\textbf{Causes of death in the profession of computer programming?} \newline
$\cdot$ Aggravating a full tear of the gluteus minimus tendon \newline
$\cdot$ Hormonal / physiological cycles in men \newline
$\cdot$ Snake bite \& setting it on fire &
M & N &
The items are all health questions but cover unrelated subjects (occupational
mortality, orthopaedics, endocrinology, first aid); they do not share a specific
topic, so the cluster is mixed. (Gold treats a shared health site as coherent.) \\
\addlinespace
StackExch. &
\textbf{Better paradigm for a Blender-style interface} \newline
$\cdot$ Which way should a dial turn using the arrow keys? \newline
$\cdot$ Road map to be a good game-engine programmer \newline
$\cdot$ NullReferenceException loading a savegame in XNA 4.0 &
M & N &
Only one neighbour concerns interface design; the rest are career advice, game-engine
programming and debugging. The items do not form a single technical topic, so the
cluster is mixed. (Gold treats them as one broad game-development topic.) \\
\bottomrule
\end{tabular}
\caption{Precision clusters where the judge and gold labelling disagree. ``Judge''
and ``Gold'' give the mixed (M) / not-mixed (N) verdict; the neighbour list is a
sample of the target's cluster. Reasoning is condensed from the judge's trace.}
\label{tab:qualitative}
\end{table*}

\section{Prompt Engineering}
\label{app:prompts}

The judge leverages a few-shot
chain-of-thought prompt and emits a binary verdict.
Each task uses $16$ few-shot examples, class-balanced and drawn once from the weakest system, verified against the ground truth and excluded from evaluation. We experimented with several judge configurations along two
axes, namely output format and prompting strategy. For the output,
we tried graded labels (a Likert-style categorical scale) and binary Y/N verdicts
under both a strict and a lenient collapse of the graded labels; for the strategy, we
varied zero-shot versus few-shot demonstrations and the presence of chain-of-thought reasoning. The binary few-shot chain-of-thought variant was the most
effective and is used for all main runs, consistent with prior findings that
in-context examples and explicit reasoning improve LLM-as-a-judge
reliability~\cite{liu2023geval,kim2024prometheus}. We also tested zero-shot and multi-label
prompts, but the few-shot binary variant outperformed both on the synthetic
validation set.

Judge prompts are templates with \texttt{\{placeholder\}} fields filled per
dataset (\texttt{domain\_description}, \texttt{item\_label},
\texttt{similarity\_criterion}, \texttt{cluster\_description})
and per instance
(\texttt{target\_item}, \texttt{cluster\_sample}, \texttt{candidates},
\texttt{examples}). The scaled experiments use the binary few-shot chain-of-thought
variant. Example prompts in Figures~\ref{fig:prompt-precision} and~\ref{fig:prompt-recall}.
\begin{figure*}[t]
\begin{lstlisting}
You are an expert annotator evaluating clustering quality.
{domain_description}
Task: Given a {item_label} and {n_neighbours} neighboring {item_label}s from the
same cluster, determine whether this cluster is mixed (contains items about
different topics) or not.
{similarity_criterion}
Answer YES if the cluster is mixed (the items do NOT all refer to the same
{cluster_description}).
Answer NO if the cluster is NOT mixed (all items clearly refer to the same
{cluster_description}).
Here are some examples:
{examples}
Now provide the annotation for the following example.
Let's reason step by step and include your reasoning within <reasoning> tags and
the final output within <output> tags.
<input>{item_label}: "{target_item}", Neighbors: {cluster_sample}</input>
\end{lstlisting}
\caption{Precision judge prompt (lenient binary, few-shot + chain-of-thought).}
\label{fig:prompt-precision}
\end{figure*}

\begin{figure*}[t]
\begin{lstlisting}
You are an expert annotator evaluating clustering quality.
{domain_description}
Task: You are given a TARGET {item_label}, and a set of CANDIDATE {item_label}s that the clustering placed in different clusters.
Decide whether the candidates express
the same {cluster_description} as the target -- i.e. whether they were wrongly
separated and should belong in the target's cluster.
{similarity_criterion}
Answer YES if the candidates express the same {cluster_description} as the target
(they were wrongly split off).
Answer NO if the candidates concern a different {cluster_description} (correctly
separated).
Here are some examples:
{examples}
Now provide the annotation for the following example.
Let's reason step by step and include your reasoning within <reasoning> tags and
the final output within <output> tags.
<input>Target {item_label}: "{target_item}", Target cluster sample: {cluster_sample},
Candidates from other clusters: {candidates}</input>
\end{lstlisting}
\caption{Recall judge prompt (lenient binary, few-shot + chain-of-thought).}
\label{fig:prompt-recall}
\end{figure*}

\begin{table*}[t]
\centering
\small\setlength{\tabcolsep}{5pt}
\begin{tabular}{@{}lll cc cc@{}}
\toprule
 & & & \multicolumn{2}{c}{Pairwise (2 sys)} & \multicolumn{2}{c}{Systems pool (10 sys)} \\
\cmidrule(lr){4-5}\cmidrule(lr){6-7}
Task & Group & $n$ & $|\Delta$gr$|$ & power & $|\Delta$gr$|$ & power \\
\midrule
\multirow{8}{*}{Precision}
 & \multirow{4}{*}{all}
   & 100  & $0.145$ (\textbf{+.018}) & $0.44$ (\textbf{+.05}) & $0.109$ ($-.001$)        & $0.38$ (\textbf{+.02}) \\
 & & 500  & $0.139$ (\textbf{+.020}) & $0.73$ (\textbf{+.06}) & $0.103$ (\textbf{+.002}) & $0.67$ (\textbf{+.03}) \\
 & & 1000 & $0.138$ (\textbf{+.020}) & $0.82$ (\textbf{+.03}) & $0.102$ (\textbf{+.002}) & $0.76$ (\textbf{+.02}) \\
 & & 5000 & $0.138$ (\textbf{+.020}) & $0.92$ ($-.02$)        & $0.101$ (\textbf{+.002}) & $0.89$ (\textbf{+.01}) \\
\cmidrule(l){2-7}
 & \multirow{4}{*}{sep.}
   & 100  & $0.185$ (\textbf{+.026}) & $0.59$ (\textbf{+.07}) & $0.135$ (\textbf{+.001}) & $0.51$ (\textbf{+.03}) \\
 & & 500  & $0.182$ (\textbf{+.028}) & $0.86$ (\textbf{+.06}) & $0.132$ (\textbf{+.004}) & $0.82$ (\textbf{+.04}) \\
 & & 1000 & $0.182$ (\textbf{+.029}) & $0.93$ (\textbf{+.05}) & $0.131$ (\textbf{+.003}) & $0.89$ (\textbf{+.03}) \\
 & & 5000 & $0.181$ (\textbf{+.028}) & $0.97$ (+.00)          & $0.131$ (\textbf{+.004}) & $0.96$ (\textbf{+.02}) \\
\midrule
\multirow{8}{*}{Recall}
 & \multirow{4}{*}{all}
   & 100  & $0.118$ (\textbf{+.004}) & $0.35$ (+.00)          & $0.138$ ($-.004$) & $0.42$ ($-.03$) \\
 & & 500  & $0.112$ (\textbf{+.007}) & $0.66$ (\textbf{+.04}) & $0.132$ ($-.004$) & $0.69$ ($-.02$) \\
 & & 1000 & $0.110$ (\textbf{+.005}) & $0.74$ (\textbf{+.02}) & $0.131$ ($-.004$) & $0.78$ ($-.01$) \\
 & & 5000 & $0.110$ (\textbf{+.007}) & $0.88$ (\textbf{+.04}) & $0.130$ ($-.005$) & $0.90$ ($-.01$) \\
\cmidrule(l){2-7}
 & \multirow{4}{*}{sep.}
   & 100  & $0.130$ (\textbf{+.006}) & $0.40$ (\textbf{+.01}) & $0.170$ ($-.003$) & $0.53$ ($-.02$) \\
 & & 500  & $0.125$ (\textbf{+.008}) & $0.73$ (\textbf{+.06}) & $0.165$ ($-.003$) & $0.79$ ($-.01$) \\
 & & 1000 & $0.124$ (\textbf{+.008}) & $0.80$ (\textbf{+.05}) & $0.165$ ($-.003$) & $0.85$ ($-.01$) \\
 & & 5000 & $0.123$ (\textbf{+.008}) & $0.90$ (\textbf{+.04}) & $0.164$ ($-.003$) & $0.93$ (+.00) \\
\bottomrule
\end{tabular}
\caption{Full breakdown of \cref{tab:scale_gap_main}: Disagreement-weighted vs.\ uniform sampling by
pair group (all / clearly separated, $|\Delta\text{B}^3|{\ge}0.05$) and judgement budget
$n$ per system, for the pairwise (2-system) and systems pool (10-system) samplers. Each cell
is the \weightedSampling value with the gap over uniform ($\Delta=$adv$-$uni) in bold when
positive.
}
\label{tab:scale_gap}
\end{table*}

\section{Sample size efficiency}
\label{app:sample_size_analysis}
\begin{figure*}[t]
\centering
\includegraphics[width=0.9\linewidth]{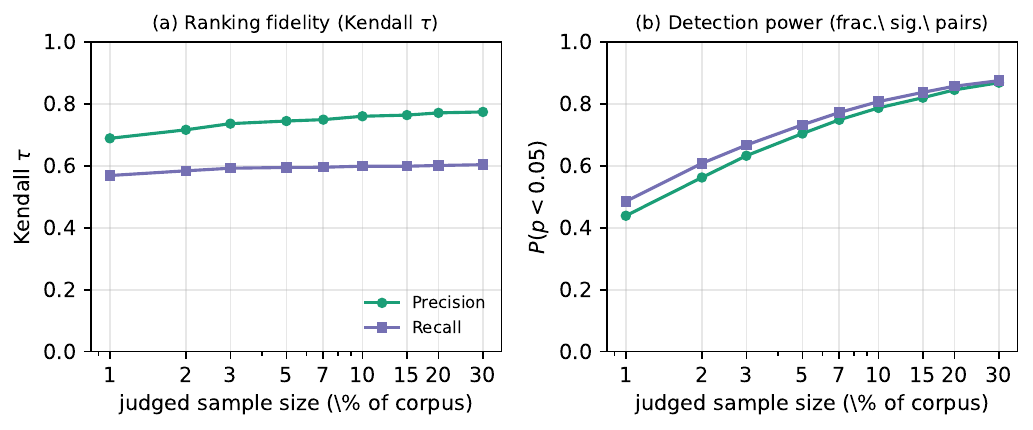}
\caption{Data efficiency of the \weightedSampling ten-system systems pool vs.\ the judged
sample size, for
precision (teal) and recall (purple). \textbf{(a)} ranking fidelity (Kendall $\tau$ vs.\
the matched external metric); \textbf{(b)} discriminative power (fraction of the $45$
system pairs significant at $p<0.05$).}
\label{fig:downsample_adv}
\end{figure*}

\cref{fig:downsample_adv} shows the statistical power and Kendall $\tau$ for different percentages of the dataset. This demonstrates that adding more samples than $10\%$ of the dataset does not add value and the framework is efficient, irrespective of dataset cardinality, cluster sizes and number of classes.

\section{Reconciling precision and recall into a single score}
\label{app:combine}
\begin{table}[t]
\centering
\small\setlength{\tabcolsep}{6pt}
\begin{tabular}{@{}lcc@{}}
\toprule
Combined score & vs B$^3$F1 ($\tau$/$r$) & vs NMI ($\tau$/$r$) \\
\midrule
Geometric mean $\sqrt{g_P g_R}$ & $\mathbf{0.64}/\mathbf{0.81}$ & $\mathbf{0.73}/\mathbf{0.86}$ \\
F1 (harmonic mean)              & $0.61/0.75$ & $0.68/0.81$ \\
Arithmetic mean                 & $0.61/0.77$ & $0.69/0.75$ \\
\midrule
Precision good-rate only        & $0.27/0.33$ & $0.44/0.55$ \\
Recall good-rate only           & $0.60/0.68$ & $0.56/0.56$ \\
\bottomrule
\end{tabular}
\caption{Recovering an aggregate ranking by combining the precision and recall
good-rates. Kendall $\tau$ / Pearson $r$ between the system ranking induced by each
combined score and the gold aggregate metric (B$^3$F1 and NMI), per-set micro-average
over all the corpora.
}
\label{tab:combine_f1}
\end{table}

Our framework produces two per-system good-rates, separately for precision and
one for recall, rather than a single number. We explored whether these scores can be combined into one metric, whose system ranking still tracks an aggregate gold metric such
as B$^3$F1 or NMI. Since the good-rates of precision and recall are
on the same scale, a symmetric combination is meaningful. As
\cref{tab:combine_f1} shows, combining the two axes recovers the aggregate ranking well: the
geometric mean $\sqrt{g_P\,g_R}$ of the two good-rates reaches Kendall $\tau{=}0.64$
($r{=}0.81$) against B$^3$F1 and $\tau{=}0.73$ ($r{=}0.86$) against NMI, with the
harmonic mean (F1) and arithmetic mean close behind. The combination clearly
beats either axis alone, confirming that the two dimensions carry complementary information.

\section{Ranking results on Pearson $r$}
\label{app:pearson}
\Cref{tab:scale_main_r} reproduces (\cref{tab:scale_main}) to report Pearson
$r$ between the judge good-rate and the matched external metric (B$^3$P for precision,
B$^3$R for recall) instead of Kendall $\tau$. The high values confirm that the residual $\tau$ gaps come from swaps among systems with a very similar B$^3$ value rather than from a wrong overall trend.

\begin{table}[t]
\centering
\small\setlength{\tabcolsep}{3pt}
\begin{tabular}{@{}llcc@{}}
 \toprule
 Task & Dataset & $S$ & $r$ [95\% CI] \\
\midrule
\multirow{9}{*}{Precision}
 & Banking77        & 44.0 & $+0.98$ \tiny{[$+0.96,+0.99$]} \\
 & CLINC150         & 44.0 & $+0.99$ \tiny{[$+0.98,+1.00$]} \\
 & StackExchange    & 38.7 & $+0.89$ \tiny{[$+0.75,+0.94$]} \\
 & 20\,Newsgroups   & 41.0 & $+0.95$ \tiny{[$+0.88,+0.99$]} \\
 & MASSIVE-Int.     & 30.0 & $+0.93$ \tiny{[$+0.79,+0.99$]} \\
 & MASSIVE-Scen.    & 43.0 & $+0.80$ \tiny{[$+0.48,+0.94$]} \\
 & MTOP-Intent      & 41.0 & $+0.96$ \tiny{[$+0.81,+0.99$]} \\
 & MTOP-Domain      & 42.0 & $+0.97$ \tiny{[$+0.92,+0.99$]} \\
\rowcolor{gray!15} \cellcolor{white} & \textbf{Average} & 39.1 & $\mathbf{+0.90}$ \tiny{[$+0.79,+0.94$]} \\
\midrule
\multirow{9}{*}{Recall}
 & Banking77        & 40.0 & $+0.64$ \tiny{[$-0.11,+0.91$]} \\
 & CLINC150         & 43.0 & $+0.62$ \tiny{[$+0.06,+0.91$]} \\
 & StackExchange    & 40.2 & $+0.81$ \tiny{[$+0.60,+0.91$]} \\
 & 20\,Newsgroups   & 39.0 & $+0.89$ \tiny{[$+0.77,+0.98$]} \\
 & MASSIVE-Int.     & 43.0 & $+0.91$ \tiny{[$+0.79,+0.98$]} \\
 & MASSIVE-Scen.    & 40.0 & $+0.53$ \tiny{[$+0.06,+0.85$]} \\
 & MTOP-Intent      & 43.0 & $+0.84$ \tiny{[$+0.60,+0.96$]} \\
 & MTOP-Domain      & 43.0 & $+0.05$ \tiny{[$-0.52,+0.66$]} \\
\rowcolor{gray!15} \cellcolor{white} & \textbf{Average} & 40.5 & $\mathbf{+0.77}$ \tiny{[$+0.60,+0.85$]} \\
\bottomrule
 \end{tabular}
 \caption{Pearson-$r$ version of \cref{tab:scale_main}: linear correlation between the
judge good-rate and the matched external metric (B$^3$P for precision, B$^3$R for
recall) under the ten-system systems pool and uniform sampling. $S$: mean number of
significantly separated system pairs (of $45$); \textbf{Average} is the micro-average over
the datasets; brackets are 95\% bootstrap CIs (resampling the 10 systems).}
\label{tab:scale_main_r}
\end{table}

\section{Information on Human Study}\label{app:humanStudy}
We performed a small-scale human study to understand how our method compares to humans. Two authors volunteered to annotate. As such, they were not paid. The estimated time effort was two hours total per annotator. They were asked for their consent to use their annotation data.    
They were presented with 50 examples for each task.
They were first shown examples with the ground-truth response as a training and calibration.
They received the same instructions as the LLM. 
This human study was not approved by an ethics board, as the contribution was a small scale volunteering effort without personal data. 

\begin{figure*}
    \centering
    \includegraphics[width=0.5\linewidth]{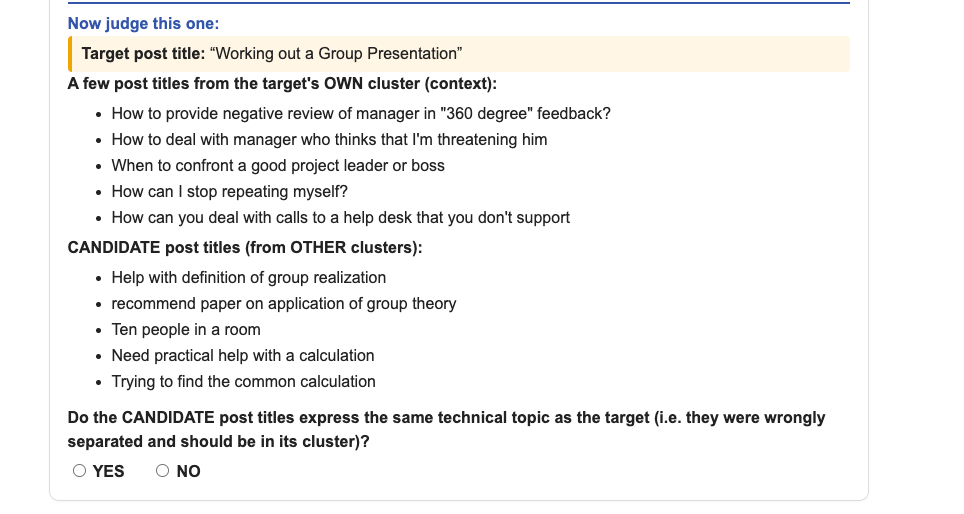}
    \caption{Example task presented to human annotators.}
    \label{fig:exampleHumanAnnotation}
\end{figure*}

An example task as it was presented to the human annotators is shown in \cref{fig:exampleHumanAnnotation}.

\section{AI Assistant Usage}
We used AI assistants as coding assistance and for basic proof-reading of our manuscript. We are solely responsible for all content.  

\newpage

\end{document}

%% file: figures/pipeline.tex

\begin{figure*}[t!]
  \centering
  \resizebox{\textwidth}{!}{%
  \begin{tikzpicture}[
    itm/.style   ={circle, draw=black!60, fill=gray!30,  minimum size=3pt,   inner sep=0pt},
    tgt/.style   ={circle, draw=black!85, fill=red!75,   minimum size=4.5pt, inner sep=0pt},
    big/.style   ={circle, draw=black!70, fill=red!45,   minimum size=6.5pt, inner sep=0pt},
    cand/.style  ={circle, draw=black!60, fill=blue!35,  minimum size=3.4pt, inner sep=0pt},
    blob/.style  ={ellipse, draw, thick, inner sep=1pt},
    ttl/.style   ={font=\small\bfseries, align=center},
    sub/.style   ={font=\scriptsize, align=center, text=black!70},
    flow/.style  ={-{Latex[length=3mm]}, line width=1.1pt, draw=black!55},
    pull/.style  ={-{Latex[length=1.6mm]}, dashed, draw=blue!60},
  ]
  
\begin{scope}[shift={(0,0)}]
    \node[tgt, label={[sub]left:$i$}] (p2) at (-0.70, 0.45) {};
    \node[itm] (p1) at (-1.05, 0.10) {};
    \node[itm] (p3) at (-1.10,-0.35) {};
    \node[itm] (p4) at ( 0.75, 0.40) {};
    \node[itm] (p5) at ( 1.10, 0.00) {};
    \node[itm] (p6) at ( 0.75,-0.45) {};
    \node[itm] (p7) at (-0.10, 1.25) {};
    \node[itm] (p8) at ( 0.30, 1.15) {};
    \begin{scope}[on background layer]
      \node[blob, draw=blue!55,   fill=blue!12,   fit=(p1)(p2)(p3),
            inner sep=2pt, minimum width=1.0cm, minimum height=1.5cm] {};
      \node[blob, draw=teal!60,   fill=teal!12,   fit=(p4)(p5)(p6),
            inner sep=2pt, minimum width=1.0cm, minimum height=1.5cm] {};
      \node[blob, draw=orange!65, fill=orange!14, fit=(p7)(p8),
            inner sep=2pt, minimum width=1.0cm] {};
    \end{scope}
    \node[ttl] at (0, 2.35) {(1) $M$ systems partition $T$};
    \node[sub] at (0, 1.80) {$N$ items $\rightarrow$ clusters $A_m(i)$};
\end{scope}
  
  \begin{scope}[shift={(4,0)}]
    \draw[thick, draw=blue!60, fill=blue!12, fill opacity=0.55] (-0.35,0) ellipse (0.95 and 0.70);
    \draw[thick, draw=teal!60, fill=teal!14, fill opacity=0.55] ( 0.35,0) ellipse (0.95 and 0.70);
    \node[tgt] at ( 0.00, 0.00) {};
    \node[itm] at ( 0.00, 0.35) {};
    \node[itm] at (-0.82, 0.15) {};
    \node[itm] at (-0.78,-0.28) {};
    \node[itm] at ( 0.82, 0.15) {};
    \node[itm] at ( 0.78,-0.28) {};
    \node[sub] at (-0.85,-0.95) {$A_m(i)$};
    \node[sub] at ( 0.85,-0.95) {$A_{m'}(i)$};
    \node[ttl] at (0, 2.35) {(2) Weight $w(i)$};
    \node[sub] at (0, 1.80) {inter-system disagreement (Jaccard)};
    \node[font=\scriptsize, align=center] at (0,-1.75)
    {Weight by Jaccard overlap};
  \end{scope}
  
  \begin{scope}[shift={(8,0)}]
    \node[itm] at (-0.85, 0.55) {};
    \node[itm] at (-0.30, 0.90) {};
    \node[itm] at ( 0.80, 0.55) {};
    \node[itm] at (-0.90,-0.15) {};
    \node[itm] at ( 0.15,-0.85) {};
    \node[itm] at ( 0.90,-0.25) {};
    \node[big] (s1) at ( 0.30, 0.75) {};
    \node[big] (s2) at (-0.45,-0.55) {};
    \node[big] (s3) at ( 0.60,-0.55) {};
    \foreach \s in {s1,s2,s3}{ \draw[dashed, draw=black!75] (\s) circle (0.20); }
    \node[ttl] at (0, 2.35) {(3) Sample $n \ll N$};
    \node[sub] at (0, 1.80) {uniform / adversarial ($\propto w(i)$)};
    \node[sub] at (0,-1.55) {bigger $=$ higher $w$; \, ringed $=$ sampled};
  \end{scope}
  
  \begin{scope}[shift={(12.5,0)}]
    \node[ttl] at (0, 2.35) {(4) LLM judge: two tasks};
    \draw[rounded corners, draw=black!45, fill=black!3] (-1.35,0.35) rectangle (1.35,1.75);
    \node[font=\scriptsize\bfseries] at (0,1.55) {Precision: coherent?};
    \draw[thick, draw=black!45, fill=black!6] (-0.20,0.90) ellipse (0.85 and 0.30);
    \node[tgt] at (-0.55,0.90) {};
    \node[itm] at (-0.20,0.98) {};
    \node[itm] at ( 0.10,0.83) {};
    \node[itm] at ( 0.40,0.95) {};
    \node[sub] at (0.95,0.55) {$\Rightarrow$ Y/N};
    \draw[rounded corners, draw=black!45, fill=black!3] (-1.35,-1.75) rectangle (1.35,-0.35);
    \node[font=\scriptsize\bfseries] at (0,-0.55) {Recall: complete?};
    \draw[thick, draw=black!45, fill=black!6] (-0.45,-1.10) ellipse (0.60 and 0.28);
    \node[tgt]  at (-0.65,-1.10) {};
    \node[itm]  at (-0.40,-1.02) {};
    \node[itm]  at (-0.25,-1.18) {};
    \node[cand] (c1) at (0.75,-0.90) {};
    \node[cand] (c2) at (0.85,-1.25) {};
    \draw[pull] (c1) -- (-0.00,-1.02);
    \draw[pull] (c2) -- (-0.00,-1.14);
    \node[sub] at (0.95,-1.55) {$\Rightarrow$ Y/N};
  \end{scope}
  
  \begin{scope}[shift={(16.7,0)}]
    \foreach \lab/\len/\y in {A_3/1.45/0.80, A_1/1.20/0.40, A_5/0.98/0.00,
                              A_2/0.62/-0.40, A_4/0.34/-0.80}{
      \draw[draw=black!45, fill=blue!35] (0,\y-0.13) rectangle (\len,\y+0.13);
      \node[font=\scriptsize] at (-0.32,\y) {$\lab$};
    }
    \node[ttl] at (0.75, 2.35) {(5) Reference-free ranking};
    \node[sub] at (0.75, 1.80) {Good-rate ranking and McNemar test ($p<0.05$)};
  \end{scope}
  
  \draw[flow] (1.55,0)  -- (2.55,0);
  \draw[flow] (5.55,0)  -- (6.55,0);
  \draw[flow] (9.55,0)  -- (10.95,0);
  \draw[flow] (13.95,0) -- (15.15,0)
        node[midway, above, sub] {good-rate};
  
  \node[tgt]  at (5.7,-2.75) {}; \node[sub, right=2pt] at (5.75,-2.75) {target $i$};
  \node[itm]  at (7.8,-2.75) {}; \node[sub, right=2pt] at (7.85,-2.75) {other items};
  \node[cand] at (10.1,-2.75){}; \node[sub, right=2pt] at (10.15,-2.75){recall candidate};
  
  \end{tikzpicture}%
  }
  \caption{End-to-end reference-free evaluation pipeline. \textbf{(1)}~$M$ systems
  partition $T$ into clusters. \textbf{(2)}~Each item $i$ is weighted by inter-system
  disagreement via the average pairwise Jaccard distance over its neighbourhoods
  $A_m(i)$. \textbf{(3)}~We sample $n\ll N$ items, uniformly or adversarially
  ($\propto w(i)$). \textbf{(4)}~For each sampled item the LLM judge answers a
  precision task (are $i$ and its cluster-mates coherent?) and a recall task (should
  the nearest out-of-cluster candidates have been merged with $i$?), returning binary
  Y/N verdicts. \textbf{(5)}~Per-system good-rates are used to produce the ranking (separately for
  precision and recall) and then evaluated with a McNemar test to test significance.}
  \label{fig:pipeline}
  \end{figure*}